%% file: main.tex
\documentclass[letterpaper]{article} %
\usepackage[preprint]{aaai2027}  %
\usepackage[hyphens]{url}  %
\usepackage{graphicx} %
\usepackage{natbib}  %
\usepackage{caption} %
\usepackage{algorithm}
\usepackage{algorithmic}
\usepackage{amsmath,amssymb}

\usepackage[table]{xcolor}
\usepackage{pifont}
\newcommand{\cmark}{\ding{51}} %
\newcommand{\xmark}{\ding{55}} %
\usepackage{multirow,makecell}
\usepackage[capitalise]{cleveref}
\usepackage{newfloat}
\usepackage{listings}
\DeclareCaptionStyle{ruled}{labelfont=normalfont,labelsep=colon,strut=off} %
\floatstyle{ruled}
\newfloat{listing}{tb}{lst}{}
\floatname{listing}{Listing}

\usepackage{booktabs}

\title{ContextPainter: Negative Context and Positive Local Modulation for Video Inpainting and Outpainting}

\author{Lina Lei$^{1*}$, Fan Li$^{1,2*}$, Chenyang Wu$^1$, Chun-Le Guo$^{1\dagger}$, Yuang Meng$^1$,\\
Xinran Qin$^2$, Dehong Kong$^2$, Renjing Pei$^2$, Chongyi Li$^1$}
\affiliations{$^1$Nankai University \qquad $^2$Huawei Noah's Ark Lab\\
\small $^*$Equal contribution \qquad $^\dagger$Corresponding author (guochunle@nankai.edu.cn)\\
\footnotesize\ttfamily
\{leilina,lifan26,chenyangwu,mya\}@mail.nankai.edu.cn \quad \{guochunle,lichongyi\}@nankai.edu.cn\\
\{qinxinran,kongdehong3,peirenjing\}@huawei.com}
\begin{document}

\maketitle
\setlength{\textfloatsep}{10pt plus 2pt minus 2pt}
\setlength{\dbltextfloatsep}{10pt plus 2pt minus 2pt}
\setlength{\floatsep}{8pt plus 2pt minus 2pt}

\begin{figure*}[tb]
  \centering
    \includegraphics[width=\linewidth]{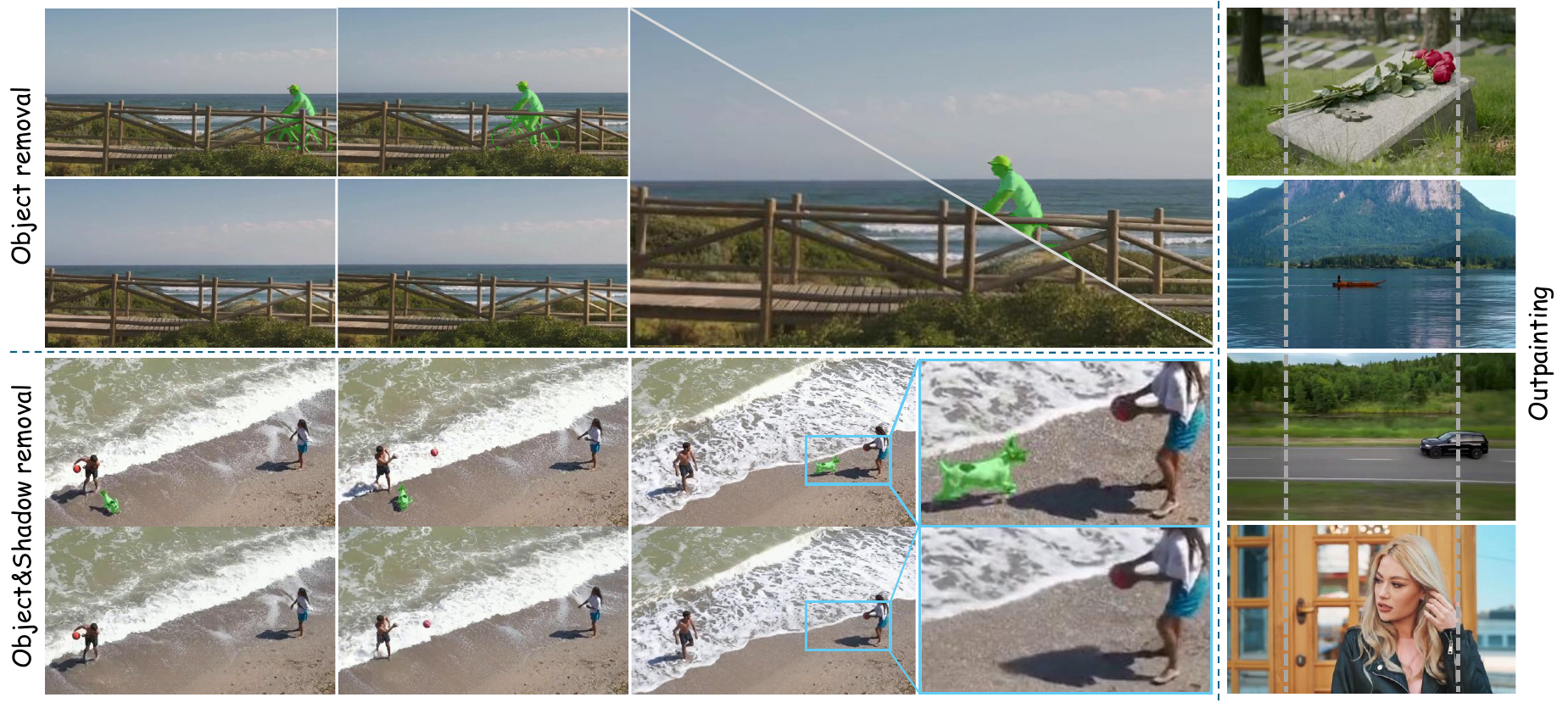}
    \captionof{figure}{
      Visual results of ContextPainter.
      ContextPainter supports both video inpainting, including object
      and shadow removal, and video outpainting.
      The green semi-transparent overlays indicate the masks, while the content outside the gray dashed lines shows the extended
      outpainting regions.
    }
  \label{fig:teaser}
\end{figure*}

\begin{abstract}
Recent diffusion-based video painting methods achieve strong generative quality, yet supporting both video inpainting and outpainting within a shared model remains challenging. 
Outpainting requires strong generative capacity for large missing regions, but this can cause undesired object regeneration in inpainting when the model relies on misleading cues such as residual shadows.
Both tasks also suffer from boundary artifacts due to insufficient use of nearby context.
In this paper, we propose ContextPainter, a diffusion-based framework that performs both inpainting and outpainting within a single model, which adopts a ControlNet-style conditional branch to preserve the base model prior and incorporate conditional information efficiently.
ContextPainter predicts a token-wise Feature Reliability Map to characterize reliable background, unreliable masked regions, and partially reliable shadow regions. 
Conditioned on this reliability, we apply two complementary self-attention logit modulations: Negative Context Modulation and Positive Local Modulation.
Negative Context Modulation suppresses attention from reliable queries to unreliable keys, reducing undesired object regeneration while improving background fidelity. 
Positive Local Modulation encourages unreliable queries to aggregate reliable evidence from local neighborhoods, improving context consistency around the mask boundary. 
Experiments demonstrate that ContextPainter achieves state-of-the-art overall performance on both video inpainting and outpainting.
\end{abstract}

\section{Introduction}
\label{sec:intro}

Video painting, which includes tasks like inpainting and outpainting, is a fundamental problem in computer vision. 
Inpainting refers to filling in missing parts of a video, while outpainting extends the video beyond its original boundaries. Both tasks require a deep understanding of the temporal and spatial coherence of video content (objects, background, and shadows).
Recent advances in generative models~\cite{rombach2022high, peebles2023scalable}, particularly those based on diffusion transformers (DiT)~\cite{peebles2023scalable}, have shown strong potential for video generation.

Although inpainting and outpainting share the goal of synthesizing plausible missing content, they impose different requirements on the model. 
Outpainting relies more heavily on generative capacity to synthesize large missing regions. However, strengthening this capacity can lead to hallucinations~\cite{zi2025minimax} (where undesired objects are generated aligned with the mask geometry) in inpainting when the model attends to unreliable cues, especially shadows.
Moreover, inconsistent use of nearby context can also lead to boundary artifacts, causing inconsistencies in context, texture, and color across regions.
We suggest that these issues are closely related to how cross-region attention operates in the self-attention block of DiT. 
Specifically, attention interactions among background, masked, and shadow regions can introduce unwanted interference, leading to artifacts and unrealistic textures.
Furthermore, boundary artifacts and texture inconsistencies will arise if the model is unable to consistently leverage nearby reliable context to guide the painting process, particularly in outpainting.

Motivated by these challenges, we propose ContextPainter, a shared framework for video inpainting and outpainting built upon a single diffusion transformer (DiT) backbone.
To incorporate conditional information efficiently while preserving the model’s generative capacity, ContextPainter employs a ControlNet-style Context Guidance Stream (CG-Stream), which encodes the masked video and downsampled mask into contextual guidance features and injects them into the DiT backbone.
Furthermore, background tokens are more reliable, masked tokens are less reliable, and shadow regions are partially reliable. 
Therefore, in order to quantify the confidence of each token in self-attention, ContextPainter predicts a token-wise Feature Reliability Map $\mathbf{r} \in [0,1]^N$ from the output features of the CG-Stream. 
Then, we modulate the self-attention logits using two complementary components: Negative Context Modulation, which suppresses the undesirable attention from reliable queries to unreliable keys to mitigate shape-following hallucinations and cross-region contamination, and Positive Local Modulation, which strengthens the attention from unreliable queries to reliable nearby keys to promote consistency in context, texture, and color around mask boundaries.

During training, ContextPainter uses a shared pipeline for both inpainting and outpainting, differing only in mask placement. 
Since practical shadows are highly correlated with lighting and the sun angle, ContextPainter also simulates the shadow based on the position of the input object mask and randomly sampled lighting angles to obtain a shadow alpha map. 
Extensive experiments demonstrate that ContextPainter consistently improves temporal coherence, boundary quality, and painting fidelity on both video inpainting and outpainting.
Our main contributions are:
\begin{itemize}
\item We present ContextPainter, a single-model framework for video inpainting and outpainting, equipped with a ControlNet-style Context Guidance Stream (CG-Stream) for conditional feature injection.
\item We introduce a token-wise Feature Reliability Map and a supervision strategy based on synthetic shadow regions.
\item We propose two reliability-driven logit modulations: Negative Context Modulation and Positive Local Modulation, which jointly mitigate shape-following hallucinations and boundary artifacts.
\end{itemize}

\section{Related Work}
\label{sec:related_work}
\subsection{Video diffusion models}
Diffusion models have achieved strong performance in image generation and editing \cite{rombach2022high, meng2021sdedit, brooks2023instructpix2pix, nitzan2024lazy, wu2025qwen}. 
Extending diffusion models to video requires effective spatiotemporal modeling, leading to approaches that augment image diffusion backbones with temporal modules
\cite{guo2023animatediff,wang2025lavie}, as well as video-native architectures that increasingly combine Transformer-based backbones with 3D latent representations
\cite{hong2022cogvideo,kong2024hunyuanvideo,wan2025wan}.
These video-native models provide strong generative priors for downstream video editing.

\subsection{Video Inpainting and Outpainting}
Video inpainting focuses on removing specific targets and synthesizing a visually plausible background. 
Earlier methods mainly propagate valid content across frames, as exemplified by ProPainter~\cite{zhou2023propainter}, whereas recent approaches increasingly employ diffusion models for stronger generative completion.
Representative methods include dedicated diffusion-based erasers~\cite{li2025diffueraser}, accelerated distillation models~\cite{zi2025minimax}, unified video editing architecture~\cite{jiang2025vace}, and methods explicitly addressing residual shadows and reflections~\cite{miao2025rose}.

Video outpainting aims to seamlessly expand spatial boundaries while strictly preserving temporal consistency. 
Existing diffusion-based methods explore coarse-to-fine masked 3D generation~\cite{fan2023hierarchical}, input-specific adaptation~\cite{wang2024your}, memory-efficient positional encoding~\cite{chen2025infinite}, and DiT-based efficient conditional branching~\cite{zhong2025outdreamer}. 
Unified editing frameworks~\cite{jiang2025vace} and geometry-aware approaches~\cite{yu2025unboxed} further improve the coherence of expanded video content.

\begin{figure*}[tb]
  \centering
    \includegraphics[width=0.97\linewidth]{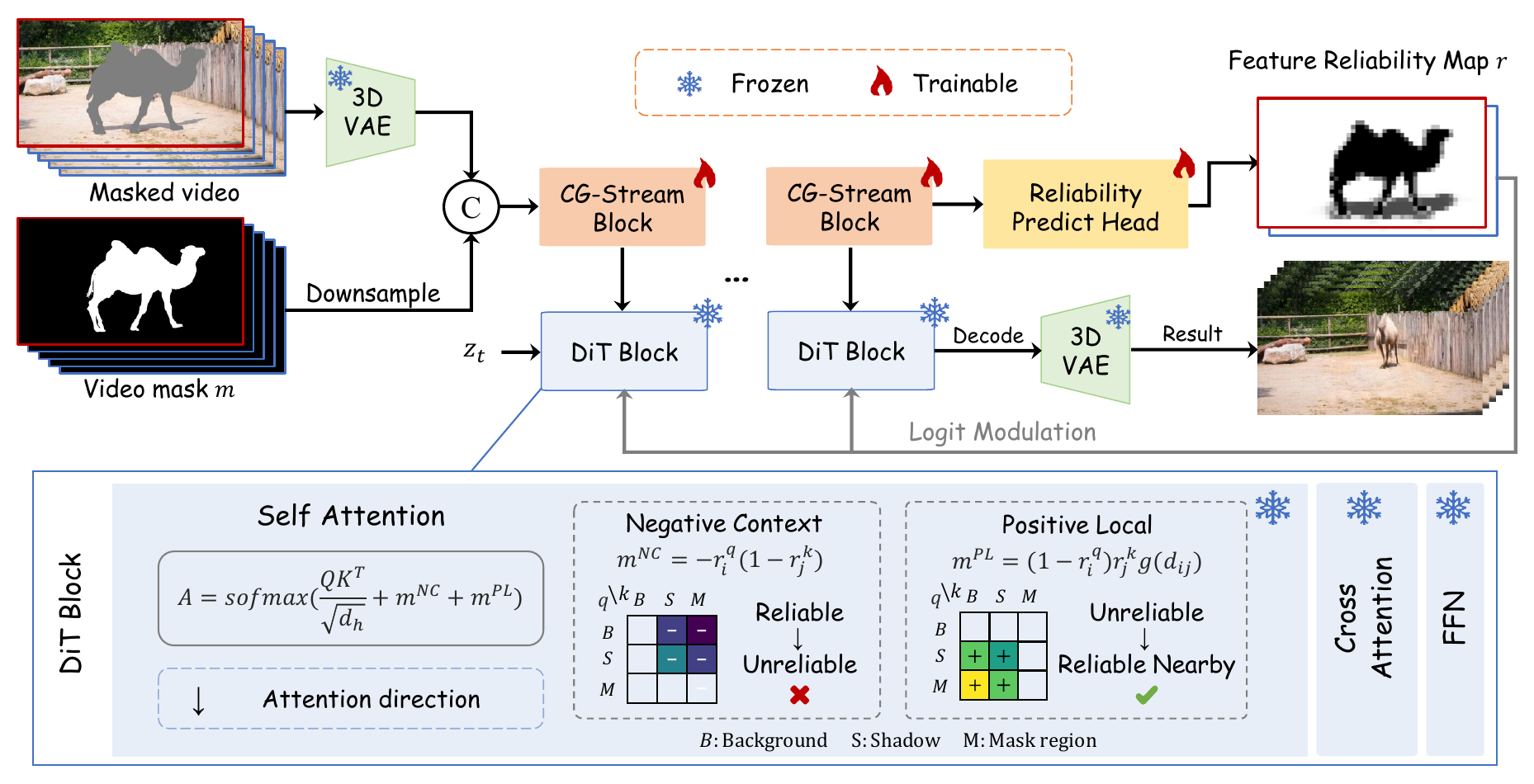}
  \caption{\textbf{ContextPainter framework.} 
  ContextPainter augments a pretrained video DiT with a ControlNet-style Context Guidance Stream (CG-Stream). 
  The masked video and downsampled mask are encoded as context, injected into the backbone, and used to predict the Feature Reliability Map $\mathbf{r}$. 
  The predicted $\mathbf{r}$ modulates self-attention logits via Negative Context and Positive Local terms, suppressing attention from reliable queries to unreliable keys and promoting attention from unreliable queries to nearby reliable evidence aggregation.}
  \label{fig:framework}
\end{figure*}

\section{Methodology}
\subsection{Overall Framework}
ContextPainter performs video inpainting and outpainting using a shared diffusion transformer (DiT) backbone and a ControlNet-style Context Guidance Stream (CG-Stream). 
Specifically, given an input video $\mathbf{x} \in \mathbb{R}^{3 \times T \times H \times W}$ and an input mask video $m \in \mathbb{R}^{3 \times T \times H \times W}$, we first encode the masked video into the latent space, producing $z_{mv} \in \mathbb{R}^{16 \times T' \times H' \times W'}$ and flatten it into a sequence of $N = T'H'W'$ tokens. 
To align with the structure of the latent vector $z_{mv}$, the mask downsampling strategy involves downsampling the first mask frame spatially, while the remaining mask frames are downsampled both spatially and temporally, resulting in $z_m \in \mathbb{R}^{3 \times T' \times H' \times W'}$. 
The mask sequence $z_m$ and the video latent $z_{mv}$ are concatenated along the channel dimension and then fed into CG-Stream.

In addition, the CG-Stream injects control features into the DiT backbone. %
To better control the generation process, we further predict a Feature Reliability Map $r \in [0,1]^N$ using a lightweight reliability predict head that operates on the output of the last block of the CG-Stream. 
Each element $r_i$ measures the reliability of token $i$ in context: background tokens are expected to have higher reliability, while masked and shadow tokens are assigned lower reliability. 
We use $r$ to modulate self-attention logits, as detailed in \cref{sec:reliability_map} and \cref{sec:logit_modulation}.

As shown in \cref{fig:framework}, during training, the 3D VAE and the pretrained DiT backbone are frozen, while the CG-Stream and the reliability prediction head remain trainable. 
We employ random masks for both tasks and additionally introduce random synthetic shadows with a certain probability in the inpainting task to enable shadow removal. 
Inpainting and outpainting differ only in mask placement, while the overall training and inference pipeline remains shared.

\subsection{Feature Reliability Map}
\label{sec:reliability_map}

We introduce a continuous feature reliability map to quantify the reliability of contextual features for video painting. 
Let the DiT latent grid be flattened into a token sequence of length $N$. We predict a reliability score for each token:
\begin{equation}
\mathbf{r}=\{r_i\}_{i=1}^{N},\qquad r_i\in[0,1],
\end{equation}
where the subscript $i$ denotes the token index. 
A higher value of $r_i$ indicates that the $i$-th token is more beneficial for the context computation in self-attention. 
Intuitively, tokens in background (known) regions should have high reliability, while tokens within the mask should have low reliability. 
For shadow removal, tokens in cast-shadow regions are expected to exhibit continuous reliability values in the range $(0,1)$, as shadows partially preserve the underlying information. 
Additionally, darker shadows correspond to lower reliability, while lighter shadows correspond to higher reliability.

We employ a lightweight reliability prediction head that operates on the output features of the last block of the CG-Stream to produce $\mathbf{r}$. 
During training, we supervise $\mathbf{r}$ using a synthetic cast-shadow pipeline. 
Since practical shadows are highly correlated with lighting and the sun angle, we simulate the shadow based on the position of the input object mask and randomly sampled lighting angles to obtain a shadow alpha map $\alpha \in [0,1]$, as detailed in the supplementary materials. 
Specifically, we set the reliability target as:
\begin{equation}
r_i=
\begin{cases}
0, & \text{masked region (unreliable)},\\
1, & \text{background (reliable)},\\
1-\alpha, & \text{shadow region (partially reliable)}.
\end{cases}
\end{equation}

At inference time, the $\mathbf{r}$ is automatically predicted, and then directly modulates the self-attention logits in our DiT blocks.

\subsection{Negative Context and Positive Local Modulation}
\label{sec:logit_modulation}
Video inpainting often suffers from \emph{shape-following hallucination}, where the model regenerates undesired objects that align with the mask geometry. 
Additionally, boundary artifacts are common in both inpainting and outpainting tasks and are difficult to completely address. 
We observe that these issues arise mainly from the self-attention token sequence, where unreliable tokens interfere with the calculation and struggle to effectively utilize reliable context. 

Motivated by this, we apply two complementary logit modulations in DiT self-attention: Negative Context Modulation and Positive Local Modulation.
Together, they address the same objective: the former suppresses undesirable attention channels (from reliable queries to unreliable keys) to mitigate hallucination, improving background fidelity, while
the latter strengthens desirable attention channels (from unreliable queries to reliable nearby keys) to promote boundary coherence by leveraging traceable local evidence.

Let the DiT latent grid be flattened into $N$ tokens. 
We use the predicted Feature Reliability Map $\mathbf{r}\in[0,1]^N$ (\cref{sec:reliability_map}) and distinguish query/key reliabilities as $r_i^{q}$ and $r_j^{k}$ to avoid ambiguity in self-attention. 
Given query/key/value vectors $(q_i,k_j,v_j)$ in a head with dimension $d_h$, we compute attention with an additive logit modulation:
\begingroup\small\begin{equation}
A_{ij}=\mathrm{softmax}_j\!\left(\frac{q_i^\top k_j}{\sqrt{d_h}} + m^{\mathrm{NC}}_{ij} + m^{\mathrm{PL}}_{ij}\right),\;
Y_i=\sum_{j} A_{ij} v_j,
\label{eq:attn_modulated}\end{equation}\endgroup
where $\mathrm{softmax}_j$ is row-wise over keys. 
The two modulation terms $m^{\mathrm{NC}}$ and $m^{\mathrm{PL}}$ are introduced below.

\subsubsection{Negative Context Modulation}
\label{sec:neg_context}
Negative Context Modulation is designed to suppress \emph{shape-following hallucination} cross-region attention from reliable queries to unreliable keys, reducing undesired object re-generation in inpainting while improving background fidelity.
For example, residual shadows and masked-region features may contain object-related cues. If reliable background queries repeatedly attend to these unreliable keys, such cues can contaminate the background representations during feature propagation. The contaminated background tokens may then be reused as contextual evidence by masked-region queries in subsequent layers, reinforcing object-like structures during denoising.

Meanwhile, the shadow and the background region overlap, with the underlying cues being partially beneficial for background restoration. 
Therefore, the shadow region is defined as partially reliable in \cref{sec:reliability_map}.

To prevent this behavior, we design Negative Context Modulation to suppress the attention from reliable queries to unreliable keys. 
Concretely, we penalize attention via a negative logit modulation:
\begin{equation}
m^{\mathrm{NC}}_{ij} = -\, r_i^{q}\,\big(1-r_j^{k}\big),
\label{eq:neg_context}
\end{equation}
where $r_i^{q}$ and $r_j^{k}$ denote the predicted reliabilities of query token $i$ and key token $j$, respectively. 
This modulation has an interpretable gating form: $r_i^{q}$ gates suppression to reliable queries, $(1-r_j^{k})$ assigns larger penalties to less reliable keys, and together they selectively attenuate the Reliable$\rightarrow$Unreliable pathway.

By explicitly weakening attention from reliable queries to unreliable keys, this reduces the influence of the shadow and object mask on the reliable context, thereby mitigating shape-following hallucination.

\begin{figure}[tb]
  \centering
  \includegraphics[width=\linewidth]{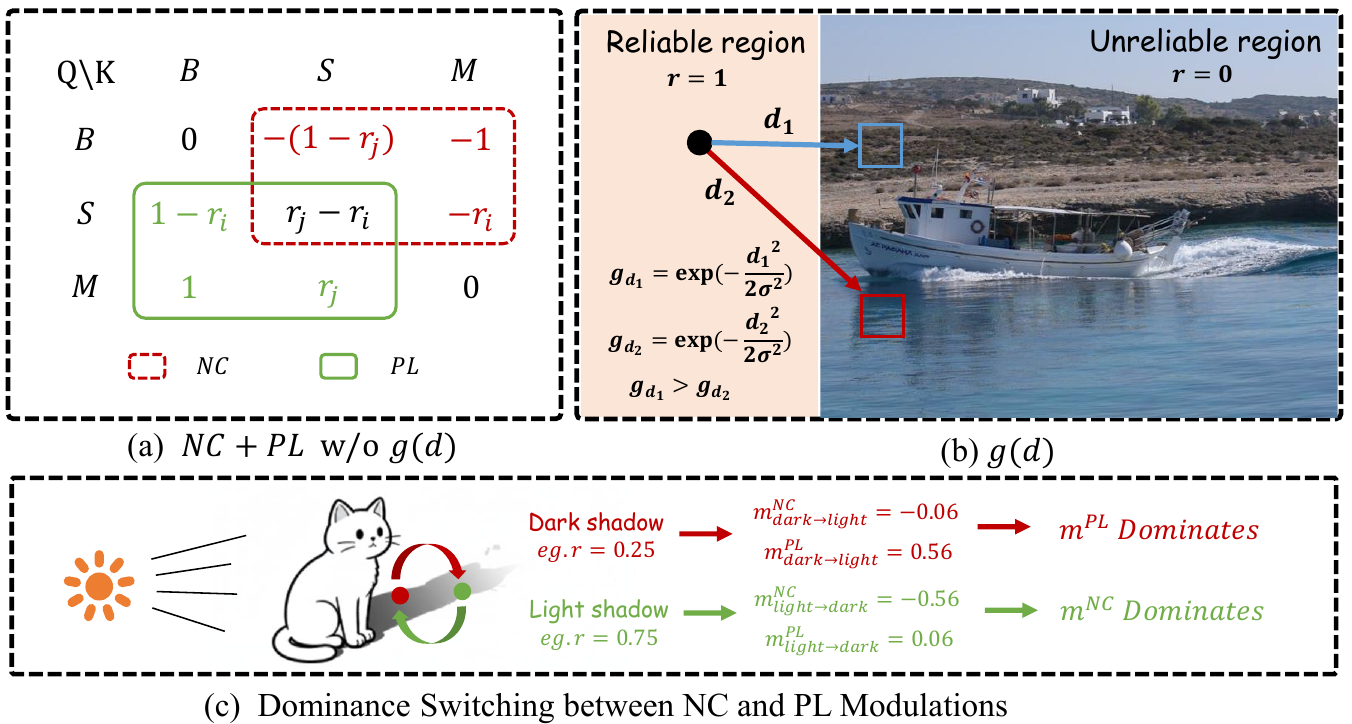}

  \caption{Illustration of the modulation mechanism.
    (a) Combined block-form modulation matrix of Negative Context (NC) and Positive Local (PL) terms for token groups $\mathbf{B}$ (background), $\mathbf{S}$ (shadow), and $\mathbf{M}$ (mask).
    (b) The distance-decay kernel $g(d)$, which constrains the Positive Local modulation to nearby reliable regions.
    (c) The dynamic dominance switching mechanism.
    Through this complementary gating ($r_i$ vs. $1-r_i$), the two terms act synergistically on different attention routes without destructive cancellation.
    }
  \label{fig:attention_bias}
\end{figure}

\begin{table*}[t]
\centering
\setlength{\tabcolsep}{2.7pt}
\begin{tabular}{lccccccccc}
\toprule
Method &
\begin{tabular}[c]{@{}c@{}}Gen.\\Model \end{tabular} &
\begin{tabular}[c]{@{}c@{}}Base\\ Diffusion\end{tabular} &
\begin{tabular}[c]{@{}c@{}}Motion\\ Smooth. $\uparrow$ \end{tabular} &
\begin{tabular}[c]{@{}c@{}}Subj.\\ Consist. $\uparrow$ \end{tabular} &
\begin{tabular}[c]{@{}c@{}}Aes.\\ Qual. $\uparrow$ \end{tabular} &
\begin{tabular}[c]{@{}c@{}}Img.\\ Qual. $\uparrow$ \end{tabular} &
PSNR $\uparrow$ & SSIM $\uparrow$ & LPIPS $\downarrow$ \\

\midrule

\rowcolor{gray!12}
\multicolumn{10}{l}{\textit{\textbf{Inpainting}}}\\
ProPainter~\cite{zhou2023propainter}      & \xmark  & --    & \textcolor{gray!60}{0.9765} & \textcolor{gray!60}{0.9471} & \textcolor{gray!60}{0.4390} & \textcolor{gray!60}{0.6143} & \textcolor{gray!60}{27.3367} & \textcolor{gray!60}{0.9396} & \textcolor{gray!60}{0.0536} \\
DiffuEraser~\cite{li2025diffueraser}     & \cmark & \textcolor{gray!60}{Image} & \textcolor{gray!60}{0.9759} & \textcolor{gray!60}{0.9535} & \textcolor{gray!60}{0.4389} & \textcolor{gray!60}{0.6182} & \textcolor{gray!60}{27.4027} & \textcolor{gray!60}{0.9072} & \textcolor{gray!60}{0.0894} \\
ROSE~\cite{miao2025rose}            & \cmark & Video & 0.9765 & 0.9489 & 0.4387 & \underline{0.6095} & \underline{26.2005} & 0.8048 & 0.1198 \\
VACE~\cite{jiang2025vace}            & \cmark & Video & 0.9711 & 0.9327 & \underline{0.4463} & \textbf{0.6559} & 19.7190 & 0.5650 & 0.1460 \\
MinimaxRemover~\cite{zi2025minimax}  & \cmark & Video & \underline{0.9779} & \underline{0.9553} & 0.4364 & 0.6037 & 25.1363 & \underline{0.8395} & \underline{0.1192} \\
\textbf{Ours}   & \cmark & Video & \textbf{0.9783} & \textbf{0.9566} & \textbf{0.4493} & 0.6079 & \textbf{27.8870} & \textbf{0.8428} & \textbf{0.1084} \\
\midrule
\rowcolor{gray!12}
\multicolumn{10}{l}{\textit{\textbf{Outpainting}}}\\
M3DDM~\cite{fan2023hierarchical}            & \cmark & Image & \underline{0.9660} & \textbf{0.9184} & 0.5050 & 0.6172 & \textbf{18.8173} & 0.5733 & 0.3181 \\
BeYourOutpainter~\cite{wang2024your} & \cmark & Image & 0.9585 & 0.9104 & 0.5000 & \textbf{0.6344} & 17.0900 & \underline{0.6122} & \underline{0.2740} \\
OutDreamer~\cite{zhong2025outdreamer}       & \cmark & Video & 0.9614 & 0.8963 & 0.4803 & 0.5440 & 18.2785 & 0.5885 & 0.3377 \\
VACE~\cite{jiang2025vace}             & \cmark & Video & 0.9531 & 0.9126 & \underline{0.5056} & 0.6129 & 16.1313 & 0.4988 & 0.3471 \\
\textbf{Ours}    & \cmark & Video & \textbf{0.9678} & \underline{0.9135} & \textbf{0.5174} & \underline{0.6265} & \underline{18.4648} & \textbf{0.6602} & \textbf{0.2540} \\
\bottomrule
\end{tabular}%

\caption{\textbf{Quantitative comparison} on inpainting and outpainting. 
`Gen. Model' indicates whether the method is a generative method. 
Base Diffusion specifies whether the diffusion backbone is image-derived (extended from T2I) or video-native.
ProPainter and DiffuEraser are noted by \textcolor{gray!60}{Gray} because ProPainter is a pixel propagation method and DiffuEraser is based on ProPainter.
\textbf{Bold}: the best.
\underline{Line}: the second best.
}
\label{tab:quant_results_combined}
\end{table*}

\subsubsection{Positive Local Modulation}
\label{sec:pos_local}
Additionally, boundary artifacts (inconsistent context, texture, and color) are common in both inpainting and outpainting tasks and are difficult to completely address. 
We therefore introduce Positive Local Modulation to explicitly promote the attention from unreliable queries to reliable nearby keys: unreliable tokens are encouraged to trace \emph{nearby} and \emph{reliable} context, mitigating boundary artifacts. 
Concretely, we add a positive local boosting term to the attention logits:
\begin{equation}
m^{\mathrm{PL}}_{ij} = \big(1-r_i^{q}\big)\, r_j^{k}\, g(d_{ij}),
\label{eq:pos_local_en}
\end{equation}
where $r_i^{q}$ and $r_j^{k}$ denote the predicted reliabilities of query token $i$ and key token $j$, respectively, $d_{ij}$ is the spatiotemporal distance on the latent grid, and $g(\cdot)$ is a distance-decay kernel (e.g., Gaussian):
\begin{equation}
g(d)=\exp\!\Big(-\frac{d^2}{2\sigma^2}\Big),
\label{eq:kernel_en}
\end{equation}
with $\sigma$ controlling the effective locality. 
This design has an interpretable gating structure: $(1-r_i^{q})$ activates the boost only for unreliable queries (i.e., tokens that require editing), $r_j^{k}$ promotes only reliable keys as evidence sources, and $g(d_{ij})$ confines the encouragement to nearby neighborhoods, preventing long-range copying that often causes mismatched textures.

Through complementary gating ($r_i^q$ vs.\ $1-r_i^q$), the two terms act synergistically without competing over the same attention routes.
As shown in \cref{fig:attention_bias}(a), NC mainly acts when the query is reliable and the key is unreliable, while PL mainly acts when the query is unreliable and the key is reliable.
Thus, for the two dominant cross-region directions(background queries attending to mask keys, and mask queries attending to background keys), only one modulation is active and the other vanishes.
The only overlap occurs for intermediate-reliability tokens such as shadows.
Even there, \cref{fig:attention_bias}(c) shows a smooth dominance switching rather than cancellation: darker-shadow tokens are mainly governed by PL, whereas lighter-shadow tokens are mainly governed by NC.
Since PL is additionally restricted to nearby reliable regions by $g(d)$, the two terms differ in both direction and spatial scope, enabling complementary rather than conflicting behavior.

\subsection{Loss Functions}
\label{sec:loss}

We optimize the diffusion model using the standard Flow-Matching objective and supervise the reliability head with an element-wise MSE loss. The total objective is
\begin{equation}
\mathcal{L}
= \mathcal{L}_{\mathrm{FM}}
+ 0.2\,\mathcal{L}_{\mathrm{rel}} .
\label{eq:total_loss}
\end{equation}

\noindent\textbf{Flow-Matching loss.}
Given a clean latent $x_0$, Gaussian noise
$\epsilon\sim\mathcal{N}(0,I)$, and noise level $\sigma\in[0,1]$, we
construct
$x_{\sigma}=(1-\sigma)x_0+\sigma\epsilon$.
Conditioned on the text and control features $c$, the model predicts the
velocity $v_{\theta}(x_{\sigma},\sigma,c)$ and is optimized toward the
target $\epsilon-x_0$:
\begin{equation}
\mathcal{L}_{\mathrm{FM}}
=
\mathbb{E}_{x_0,\epsilon,\sigma}
\left[
w(\sigma)
\left\|
v_{\theta}(x_{\sigma},\sigma,c)-(\epsilon-x_0)
\right\|_2^2
\right],
\label{eq:fm_loss}
\end{equation}
where $w(\sigma)$ balances different noise levels.

\noindent\textbf{Feature reliability prediction loss.}
We attach the reliability prediction head to estimate a token-wise \emph{Feature Reliability Map} on the latent grid, denoted as $\hat{\mathbf{r}}\in[0, 1]^{T'\times H'\times W'}$. 
The prediction is supervised by the target reliability map $\mathbf{r}$ constructed from the mask and the shadow alpha map $\alpha \in [0, 1]$. We employ an element-wise mean squared error:
\begin{equation}
\mathcal{L}_{\mathrm{rel}}
= \mathbb{E}\Big[ \| \hat{\mathbf{r}} - \mathbf{r} \|_2^2 \Big],
\label{eq:rel_loss}
\end{equation}

\section{Experiments}

\subsection{Experimental Setup}

\paragraph{Training Data.}

We jointly train ContextPainter on images and videos. COCO~\cite{lin2014microsoft} is used only during the early training stage, while the video training set consists of OpenVid-1M~\cite{nan2024openvid} and an additional 300K text-to-video samples generated by Wan2.1~\cite{wan2025wan}.
Training masks are obtained from SA-V and online-synthesized random masks.
Synthetic cast shadows are injected into inpainting samples with a probability of $0.1$. 
Further details of data preprocessing, mask generation, and shadow synthesis are provided in the supplementary material.

\begin{figure*}[tb]
  \centering
    \includegraphics[width=0.95\linewidth]{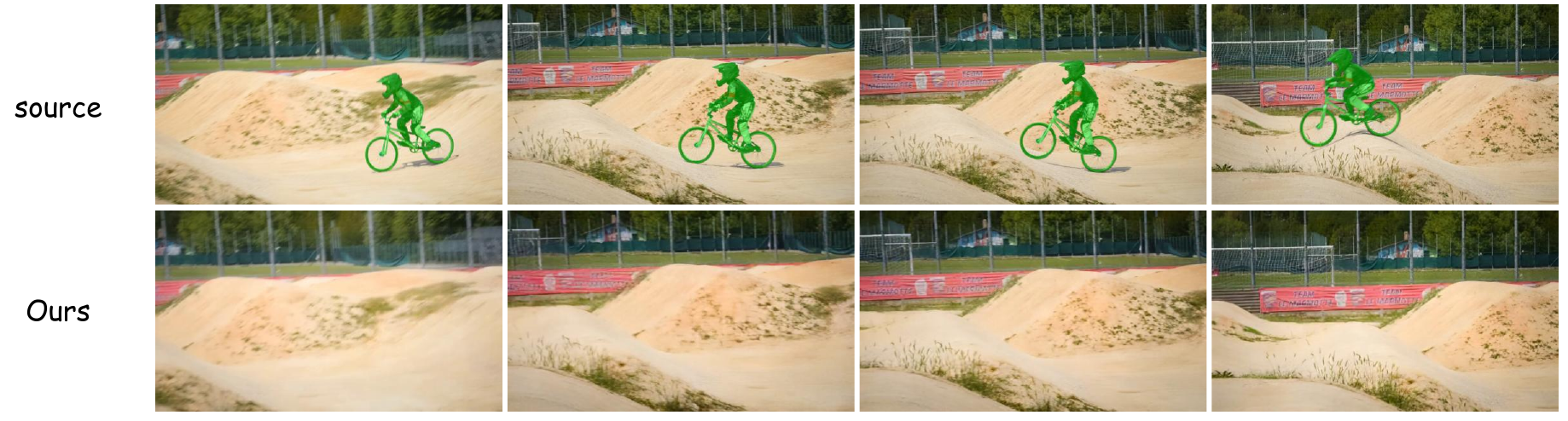}
  \caption{The visual results of our ContextPainter for inpainting. 
  The first row shows the input video and the corresponding mask. 
  The second row presents the output of our method.}
  \label{fig:inpaint}
\end{figure*}

\begin{figure*}[tb]
  \centering
    \includegraphics[width=0.95\linewidth]{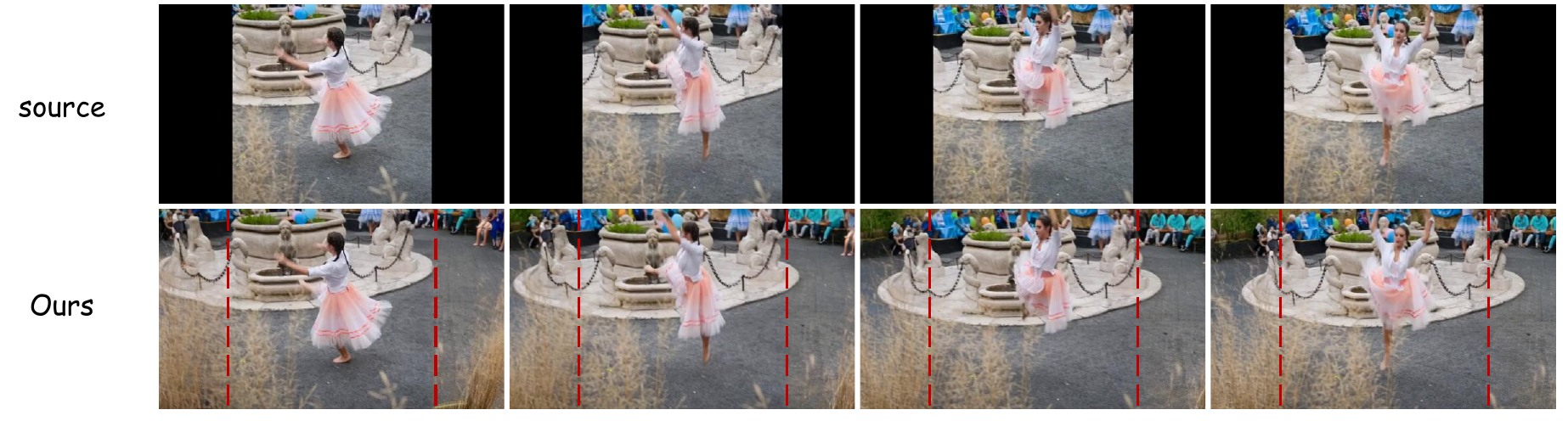}
  \caption{The visual results of our ContextPainter for outpainting. 
  The red dashed lines indicate the mask boundary, and the left and right sides correspond to the synthesized outpainted regions.}
  \label{fig:outpaint}
\end{figure*}

\paragraph{Training Details.}
We initialize ContextPainter from Wan2.1-1.3B and use a
$10$-block CG-Stream. The model is trained at a resolution
of $480\times832$ for $20$K steps with a learning rate of
$5\times10^{-5}$ and a batch size of $192$. Additional
initialization and implementation details are provided in the supplementary material.

\paragraph{Evaluation Protocol.}
We evaluate all methods on the DAVIS~\cite{DBLP:conf/cvpr/PerazziPMGGS16} dataset. 
Task-specific captions are generated using Qwen-VL, with
masked foreground subjects excluded from the inpainting
captions. 
We compare with ProPainter~\cite{zhou2023propainter},
DiffuEraser~\cite{li2025diffueraser},
ROSE~\cite{miao2025rose}, VACE~\cite{jiang2025vace}, and
MinimaxRemover~\cite{zi2025minimax} for inpainting, and
M3DDM~\cite{fan2023hierarchical},
BeYourOutpainter~\cite{wang2024your},
OutDreamer~\cite{zhong2025outdreamer}, and
VACE~\cite{jiang2025vace} for outpainting.
We report no-reference metrics from VBench~\cite{huang2024vbench}, including motion smoothness, subject consistency, aesthetic quality, and imaging quality, and additionally report full-reference metrics PSNR, SSIM, and LPIPS~\cite{DBLP:conf/cvpr/ZhangIESW18}. 
Since DAVIS lacks paired ground-truth for edited results, we follow the ProPainter evaluation protocol by applying random masks and random synthetic shadows to construct pseudo ground-truth comparisons. 
Finally, to more comprehensively assess semantic plausibility and editing correctness, we also employ a large-model-based evaluation that scores painting plausibility and temporal consistency.

\subsection{Quantitative Comparison}
\cref{tab:quant_results_combined} reports the quantitative results for inpainting and outpainting.

\begin{table}[t]
\centering
\small
\setlength{\tabcolsep}{2.2pt}
\renewcommand{\arraystretch}{1.05}

\begin{tabular}{@{}lcccccc@{}}
\toprule
&
\multicolumn{3}{c}{Gemini} &
\multicolumn{3}{c}{User} \\
\cmidrule(lr){2-4}
\cmidrule(lr){5-7}

Method &
Plaus. &
Consist. &
Total &
Plaus. &
Consist. &
Total \\
\midrule

\rowcolor{gray!12}
\multicolumn{7}{l}{\textit{\textbf{Inpainting}}} \\

ProPainter
& 0.5683 & 0.7878 & 0.6781
& 0.5433 & 0.6267 & 0.5850 \\

DiffuEraser
& 0.6733 & 0.8522 & 0.7628
& 0.5600 & 0.6767 & 0.6184 \\

ROSE
& 0.7422 & 0.7967 & 0.7695
& 0.6200 & 0.6100 & 0.6150 \\

VACE
& 0.6011 & 0.8522 & 0.7267
& 0.4667 & 0.7067 & 0.5867 \\

\scalebox{0.86}[1]{MinimaxRemover}
& 0.6589 & 0.9033 & 0.7811
& 0.5767 & 0.8133 & 0.6950 \\

\textbf{Ours}
& \textbf{0.8322}
& \textbf{0.9178}
& \textbf{0.8750}
& \textbf{0.8467}
& \textbf{0.8700}
& \textbf{0.8583} \\

\midrule
\rowcolor{gray!12}
\multicolumn{7}{l}{\textit{\textbf{Outpainting}}} \\

M3DDM
& 0.5889 & 0.8244 & 0.7067
& 0.6800 & 0.7400 & 0.7100 \\

\scalebox{0.80}[1]{BeYourOutpainter}
& 0.8344 & 0.7744 & 0.8044
& 0.5700 & 0.6100 & 0.5900 \\

OutDreamer
& 0.6889 & 0.5933 & 0.6411
& 0.5767 & 0.6500 & 0.6134 \\

VACE
& 0.8600 & 0.8233 & 0.8417
& 0.7133 & 0.7500 & 0.7317 \\

\textbf{Ours}
& \textbf{0.8944}
& \textbf{0.8756}
& \textbf{0.8850}
& \textbf{0.8100}
& \textbf{0.8367}
& \textbf{0.8234} \\

\bottomrule
\end{tabular}
\caption{\textbf{VLM evaluation} and user study on inpainting and outpainting.}
\label{tab:llm_eval_userstudy_combined}
\end{table}

\textbf{Inpainting.}
ContextPainter achieves the best \emph{Motion Smoothness}, \emph{Subject Consistency}, and \emph{Aesthetic Quality}, and also obtains the highest PSNR. 
Notably, ProPainter is a propagation-based method, whereas DiffuEraser builds upon ProPainter with an image-diffusion backbone. Both methods achieve strong full-reference scores, but \cref{tab:llm_eval_userstudy_combined} shows that these scores do not necessarily align with VLM and human judgments.
In contrast, our method adopts a video-native DiT backbone and performs both tasks under a shared generative formulation.
VACE attains high \emph{Image Quality} but substantially weaker full-reference scores, which is consistent with its tendency to synthesize content aligned with the mask geometry rather than recovering the underlying structure.

\textbf{Outpainting.}
ContextPainter achieves the best Motion Smoothness and
Aesthetic Quality, together with the best SSIM and LPIPS.
M3DDM obtains slightly higher Subject Consistency and PSNR,
but its generated regions are visibly over-smoothed,
illustrating the smoothing bias of reconstruction-oriented
metrics.

Beyond standard metrics, we also report \textbf{VLM evaluation} and a \textbf{user study} (\cref{tab:llm_eval_userstudy_combined}). 
Gemini 2.5 Pro~\cite{team2023gemini} evaluates each result along two dimensions: (i) painting plausibility, including removal completeness for inpainting and expansion plausibility for outpainting, and (ii) temporal consistency.
Human participants assess the same two criteria.
Plausibility and Consistency scores are normalized to $[0,1]$, and the Total score is computed as their average.
Consistent VLM and user-study gains further confirm ContextPainter's improved perceptual quality across both tasks.

\begin{table}[t]
\centering
\small
\setlength{\tabcolsep}{1.8pt}
\renewcommand{\arraystretch}{1.05}

\setlength{\tabcolsep}{1pt}
\begin{tabular}{@{}lccccccc@{}}
\toprule
Variant &
\begin{tabular}[c]{@{}c@{}}Motion\\ Smooth.\end{tabular} &
\begin{tabular}[c]{@{}c@{}}Subj.\\ Consist.\end{tabular} &
\begin{tabular}[c]{@{}c@{}}Aes.\\ Qual.\end{tabular} &
\begin{tabular}[c]{@{}c@{}}Img.\\ Qual.\end{tabular} &
PSNR $\uparrow$ &
SSIM $\uparrow$ &
LPIPS $\downarrow$ \\
\midrule

\rowcolor{gray!12}
\multicolumn{8}{l}{\textit{\textbf{Inpainting}}} \\

w/o NC
& 0.9769
& 0.9515
& 0.4418
& 0.5965
& 26.7299
& 0.8333
& 0.1124 \\

w/o PL
& 0.9772
& 0.9502
& 0.4406
& 0.5922
& 26.9879
& 0.8334
& 0.1132 \\

\textbf{Ours}
& \textbf{0.9783}
& \textbf{0.9566}
& \textbf{0.4493}
& \textbf{0.6079}
& \textbf{27.8870}
& \textbf{0.8428}
& \textbf{0.1084} \\

\midrule

\rowcolor{gray!12}
\multicolumn{8}{l}{\textit{\textbf{Outpainting}}} \\

w/o NC
& 0.9651
& 0.9129
& 0.5174
& 0.6174
& 17.4181
& 0.6523
& 0.2563 \\

w/o PL
& 0.9664
& 0.9117
& 0.5144
& 0.6181
& 17.4340
& 0.6488
& 0.2620 \\

\textbf{Ours}
& \textbf{0.9678}
& \textbf{0.9135}
& \textbf{0.5174}
& \textbf{0.6265}
& \textbf{18.4648}
& \textbf{0.6602}
& \textbf{0.2540} \\

\bottomrule
\end{tabular}%

\caption{\textbf{Core ablations} of Negative Context
Modulation (NC) and Positive Local Modulation (PL).
Additional architecture and reliability-supervision ablations
are provided in the supplementary material.}
\label{tab:ablation_results}
\end{table}

\subsection{Qualitative Comparison}

\paragraph{Inpainting.}
\cref{fig:inpaint} presents representative inpainting results.
ContextPainter removes both the target object and its
associated cast shadow while reconstructing spatially
coherent background content.
The generated regions remain
stable across frames without noticeable object regeneration
or boundary flickering. 
Complete comparisons with existing
methods are provided in the supplementary material.

\paragraph{Outpainting.}

\cref{fig:outpaint} presents representative outpainting
results with an expansion ratio of $0.73$, enlarging the
original resolution from $480\times480$ to $480\times832$.
ContextPainter generates coherent structures and textures
outside the visible region while maintaining smooth
transitions across the mask boundaries. The synthesized
content also remains geometrically and temporally consistent
across frames. Complete comparisons with existing methods
are provided in the supplementary material.

\subsection{Ablation Study}
We evaluate the two proposed attention modulations in
\cref{tab:ablation_results}. 
Removing either NC or PL
consistently degrades performance on both tasks, while the
complete model achieves the best overall results. 
Additional
ablations on the number of CG-Stream blocks, reliability prediction
head, and reliability supervision are reported in the
supplementary material.

\begin{figure}[tb]
  \centering
    \includegraphics[width=\linewidth]{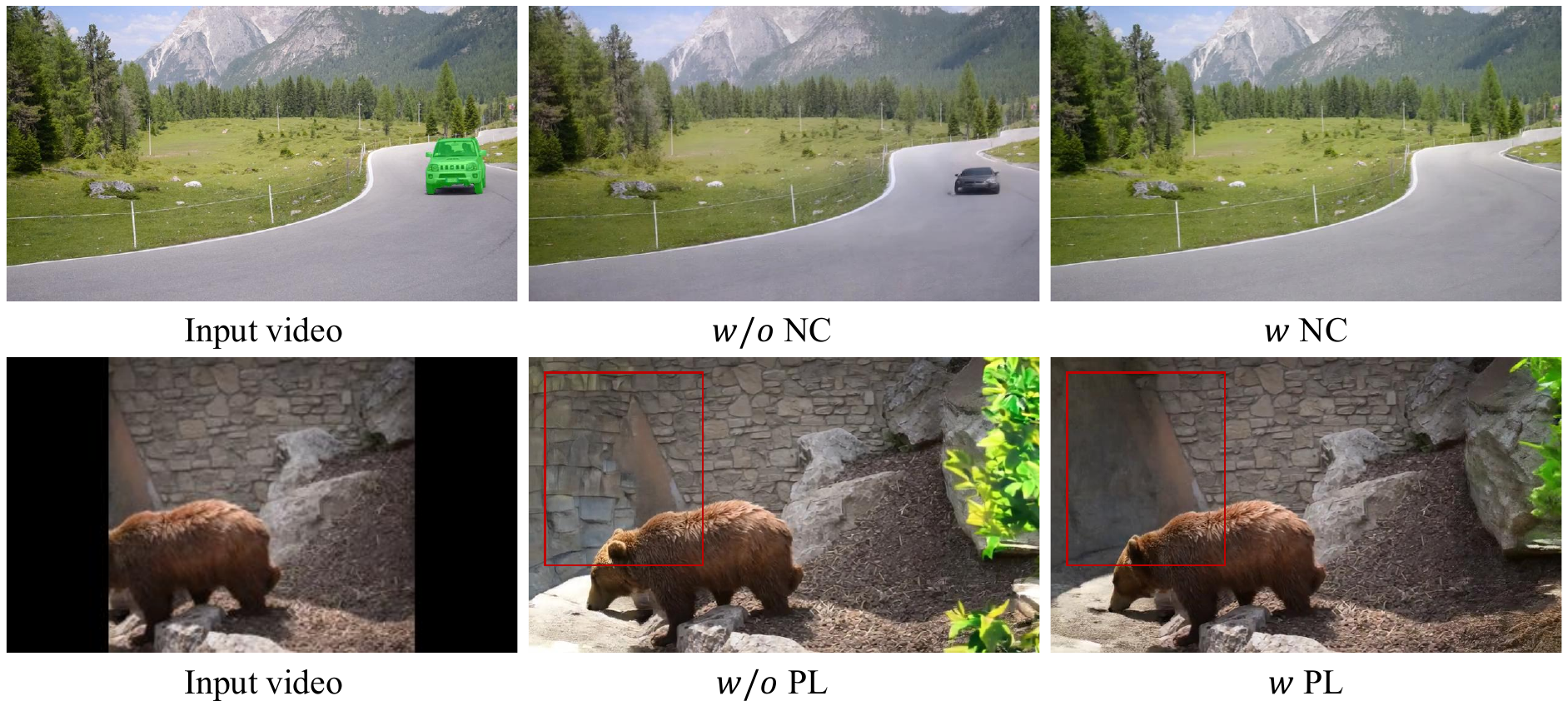}
  \caption{\textbf{Qualitative ablations of NC and PL.}
  Top: without NC, part of the removed object is regenerated
  inside the edited region. Bottom: without PL, the generated region exhibits less consistent textures and more visible
  boundary discontinuities.}
  \label{fig:ablation}
\end{figure}

\begin{figure}[tb]
  \centering
    \includegraphics[width=\linewidth]{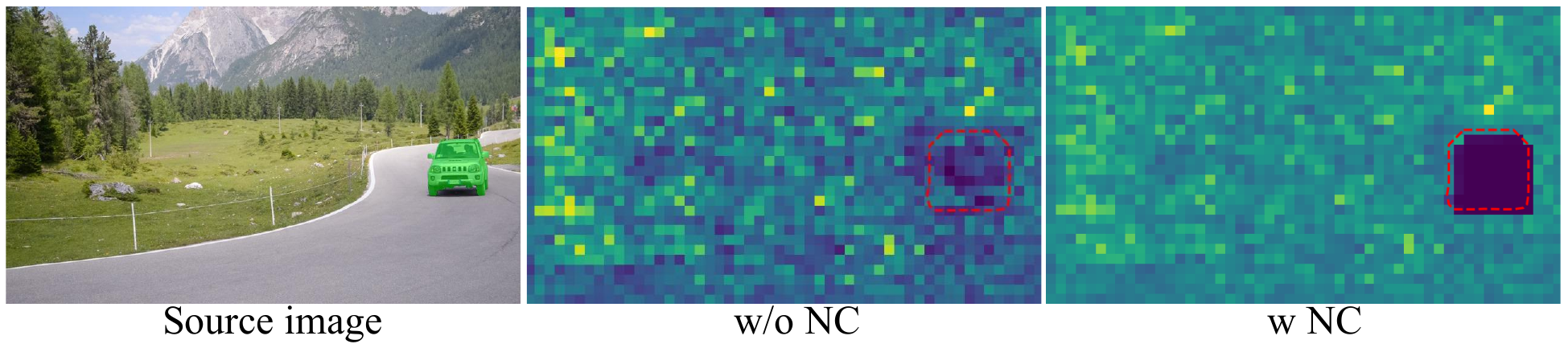}
  \caption{\textbf{Attention visualization without and with NC.} Without NC, stronger attention responses remain in the
  unreliable masked region. NC suppresses these responses and
  reduces the propagation of misleading object-related cues.}
  \label{fig:heatmap}
\end{figure}

\textbf{Effect of Negative Context Modulation.} 
Without NC, the model is more susceptible to
shape-following hallucinations.
In \cref{fig:ablation} (Top), the target object (car) partially reappears after removal. 
\cref{fig:heatmap} further analyzes the attention emitted by reliable background queries across multiple DiT blocks. 
Without NC, a substantial portion of the attention remains concentrated on unreliable masked tokens, allowing object-related features to enter the background representation and persist during subsequent feature propagation. With NC, the Reliable-to-Unreliable attention pathway is consistently suppressed from early to late layers. 
As a result, the background tokens remain cleaner and provide more reliable contextual evidence for masked-region reconstruction in later blocks, explaining why the removed object is less likely to reappear in \cref{fig:ablation}.
This observation is consistent with the degradation in both no-reference and full-reference metrics reported in \cref{tab:ablation_results}.

\textbf{Effect of Positive Local Modulation.} 
Without PL, the synthesized content is less compatible with the surrounding context and exhibits more visible boundary discontinuities. 
As shown in the bottom row of \cref{fig:ablation}, enabling PL produces local textures and appearance that better match the adjacent known regions. 
These qualitative results are consistent with the improved quality scores, PSNR, SSIM, and LPIPS obtained by the complete model in \cref{tab:ablation_results}.

\section{Conclusion}
In this work, we present ContextPainter, a shared video-DiT framework for video inpainting and outpainting.
By introducing Negative Context Modulation and Positive Local Modulation, we address critical challenges such as shape-following hallucination and boundary artifacts. 
These techniques enhance the model's ability to preserve reliable context while encouraging coherent boundary reconstruction, making them particularly effective for video inpainting and outpainting tasks. 
Our method provides a robust solution for high-quality video painting with improved background fidelity and boundary coherence.

\clearpage
\twocolumn[\centering\Large\bfseries Supplementary Material\par\vspace{1em}]
\setcounter{section}{0}
\renewcommand{\thesection}{S\arabic{section}}
\renewcommand{\thesubsection}{\thesection.\arabic{subsection}}
\setcounter{figure}{0}\renewcommand{\thefigure}{S\arabic{figure}}
\setcounter{table}{0}\renewcommand{\thetable}{S\arabic{table}}
\setcounter{equation}{0}\renewcommand{\theequation}{S\arabic{equation}}
\setcounter{algorithm}{0}\renewcommand{\thealgorithm}{S\arabic{algorithm}}
\input{supplement}

\bibliography{aaai2027}
\end{document}

%% file: supplement.tex
\section{Overview}
\begin{figure}[tb]
  \centering
    \includegraphics[width=\linewidth]{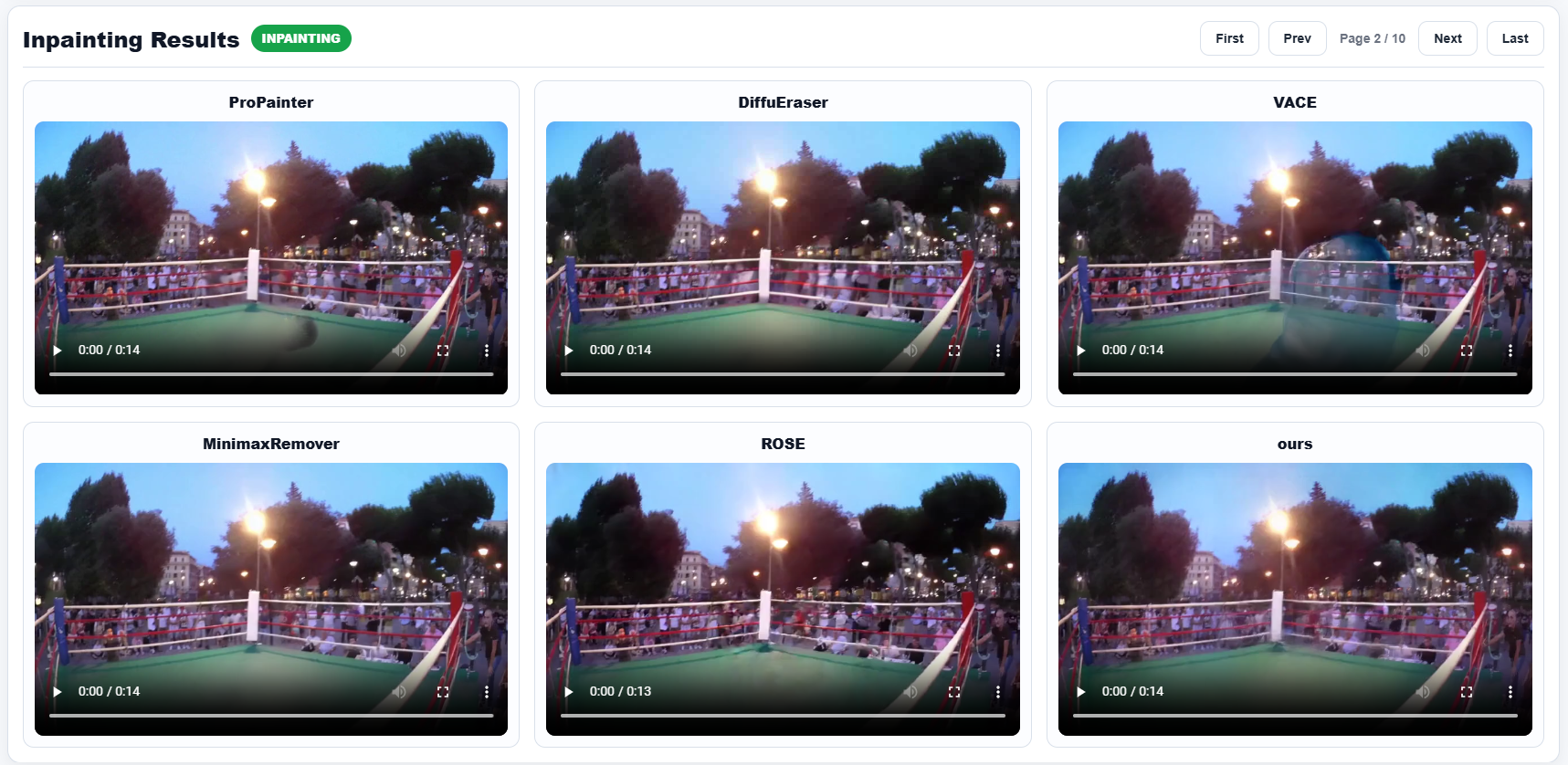}
    \rule{\linewidth}{0pt}
  \caption{Screenshots of our web demo, \textit{VideoDisplayer.html}. You can navigate between pages by clicking the controls in the upper-right corner.}
  \label{fig:shoot}
\end{figure}

This supplementary material provides additional technical details that complement the main paper.
Figure~\ref{fig:shoot} shows the video comparison interface.
It displays results from different methods side by side for qualitative evaluation.

\section{Data Synthesis Pipeline}
\subsection{Raw Data Preprocessing}
We first filter video clips in OpenVid-1M with resolution lower than 480p to ensure sufficient spatial quality for model training. 
For the removed low-resolution clips, we reuse their corresponding captions and employ Wan2.1-1.3B to regenerate approximately 300K synthetic videos. 
For Panda-10M, we first use Qwen-VL~\cite{bai2025qwen3} to extract the main subject descriptions for a subset of videos. 
Then, we use Grounding DINO~\cite{liu2024grounding} to localize the target object according to the extracted subject description, and feed the detected bounding boxes into SAM2~\cite{ravi2024sam2} to obtain the corresponding subject masks across video frames.

\subsection{Random Mask Synthesis}
As shown in Algorithm~\ref{alg:mask_synthesis}, we synthesize two types of random masks.
For \textbf{inpainting}, we build upon the random mask synthesis strategy of ProPainter~\cite{zhou2023propainter} and further improve its temporal dynamics. 
We generate dynamic free-form masks with irregular shapes and evolve them with translation, smooth perturbation, scaling, and rotation, yielding more realistic occlusions and missing regions.
For \textbf{outpainting}, we construct temporally consistent masks by retaining one contiguous visible region and masking the remainder for extrapolation.
The mask is sampled in horizontal or vertical mode with equal probability.
The visible region spans the full height or width, while the other dimension is randomly sampled from 60\% to 90\% of the frame size and randomly positioned, resulting in missing regions on one or multiple sides.
The same mask is used for all frames to match the static canvas-expansion setting.

\begin{algorithm}[ht]
    \caption{Random Mask Synthesis}
    \label{alg:mask_synthesis}
    \renewcommand{\algorithmicrequire}{\textbf{Input:}}
    \renewcommand{\algorithmicensure}{\textbf{Output:}}
    
    \begin{algorithmic}[1]
    \REQUIRE Video length $T$, frame height $H$, frame width $W$, mask type $\tau \in \{\text{inpaint}, \text{outpaint}\}$
    \ENSURE Mask sequence $\mathbf{M} = \{M_t\}_{t=1}^{T}$
    
    \IF{$\tau = \text{inpaint}$}
        \STATE Randomly sample the polygon edge number and contour perturbation ratio
        \STATE Generate a base random region $R$ with irregular contour and optional texture lines
        \STATE Randomly initialize its position $(x_0, y_0)$ and motion state $(s, \theta, \omega)$
        \STATE Initialize scale and rotation states for temporal transformation
        \FOR{$t = 1$ to $T$}
            \STATE Smoothly update the scale and rotation of $R$
            \STATE Resize and rotate $R$ to obtain the current region $R_t$
            \STATE Update the mask position using curved motion with stochastic perturbation
            \STATE Paste $R_t$ onto an empty canvas of size $H \times W$ to obtain mask $M_t$
        \ENDFOR
    
    \ELSIF{$\tau = \text{outpaint}$}
        \STATE Randomly choose the outpainting direction: horizontal or vertical
        \STATE Randomly sample a valid retained region ratio
        \STATE Determine the retained rectangle $\Omega_{\text{keep}}$
        \STATE Construct a binary mask $M$ where $\Omega_{\text{keep}}$ is set to $0$ and the remaining area is set to $1$
        \FOR{$t = 1$ to $T$}
            \STATE Copy $M$ as the mask of the current frame, i.e., $M_t \leftarrow M$
        \ENDFOR
    \ENDIF
    
    \STATE \textbf{return} $\mathbf{M} = \{M_t\}_{t=1}^{T}$
    \end{algorithmic}
\end{algorithm}

\begin{figure}[tb]
  \centering
    \includegraphics[width=\linewidth]{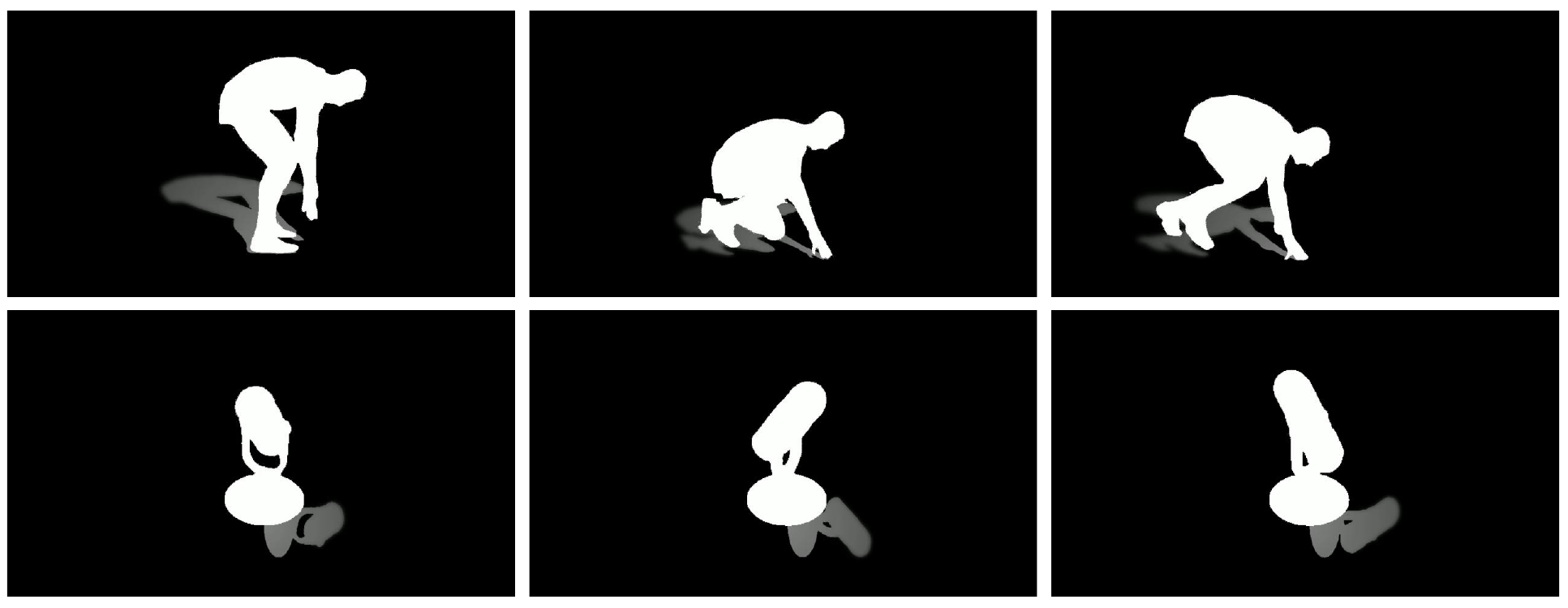}
    \rule{\linewidth}{0pt}
  \caption{Examples of random shadow synthesis. The generated mask regions are projected into plausible cast shadows under sampled lighting conditions, with additional blur and opacity decay for realism.}
  \label{fig:shadow}
\end{figure}

\subsection{Random Shadow Synthesis}
We synthesize realistic cast shadows based on the generated mask regions. 
For each mask, we first estimate its bottom supporting point as the shadow anchor. 
Then, a random sunlight configuration, including azimuth, elevation, and opacity, is sampled to determine the projection direction and intensity of the shadow. 
Based on the anchor point and the sampled lighting parameters, we compute an affine projection matrix and project the mask region into a corresponding shadow region.

To enhance realism, we further apply distance-aware blur and opacity decay to the projected shadow. 
Specifically, regions farther from the anchor point are assigned stronger blur and lower intensity, mimicking the gradual softening and attenuation of real cast shadows. 
In addition, to reduce temporal flickering in videos, we smooth the anchor trajectory across frames using exponential moving averaging, resulting in temporally stable shadow synthesis. 
The shadow generation process is summarized in Algorithm~\ref{alg:shadow_synthesis}.
Examples of the synthesized shadows are shown in Fig.~\ref{fig:shadow}.

\begin{algorithm}[ht]
    \caption{Random Shadow Synthesis}
    \label{alg:shadow_synthesis}
    \renewcommand{\algorithmicrequire}{\textbf{Input:}}
    \renewcommand{\algorithmicensure}{\textbf{Output:}}
    
    \begin{algorithmic}[1]
    \REQUIRE Mask sequence $\mathbf{M} = \{M_t\}_{t=1}^{T}$, frame height $H$, frame width $W$
    \ENSURE Shadow alpha maps $\alpha = \{\alpha_t\}_{t=1}^{T}$
    
    \STATE Randomly sample a sunlight configuration $\mathbf{c}$, including azimuth, elevation, and opacity
    \STATE Initialize the anchor stabilizer
    \FOR{$t = 1$ to $T$}
        \STATE Extract the bottom supporting point of $M_t$ as the shadow anchor $(a_x, a_y)$
        \STATE Smooth the anchor trajectory using exponential moving average
        \STATE Expand the mask canvas to avoid boundary truncation during projection
        \STATE Compute an affine projection matrix according to $(a_x, a_y)$ and sunlight configuration $\mathbf{c}$
        \STATE Warp the mask by affine transformation to obtain the raw shadow region
        \STATE Crop the projected shadow back to the original frame size
        \STATE Compute the distance map from each pixel to the anchor point
        \STATE Apply distance-aware blur by blending sharp and blurred shadow layers
        \STATE Apply opacity decay according to the distance map
        \STATE Obtain the final shadow alpha map $\alpha_t$
    \ENDFOR
    
    \STATE \textbf{return} $\alpha = \{\alpha_t\}_{t=1}^{T}$
    \end{algorithmic}
\end{algorithm}

\section{Reliability Prediction Head}

Given the output feature of the last block in CG-Stream, we predict the reliability map
$r \in [0,1]^N$. 
Specifically, the token features are reshaped to the video latent grid and processed by a lightweight 3D convolutional head to produce a single-channel reliability logit volume, which is then converted to $r$ via a sigmoid activation.

The predicted map assigns high reliability to clean background
tokens, low reliability to masked tokens, and continuous
intermediate reliability to shadow-affected tokens according to
their opacity.
It therefore provides a direct signal for the logits modulation mechanism in the main paper, helping suppress unreliable propagation and better leverage reliable context.

\section{Implementation Details}

All experiments are implemented in PyTorch 2.4 and BF16 precision. We train ContextPainter for 20K steps
at a resolution of $480\times832$ using AdamW with a learning rate of
$5\times10^{-5}$ and a global batch size of 192. 
We use a 10-block CG-Stream, inject its cached control features into the DiT
backbone every three blocks, set the reliability loss weight to $0.2$ and the synthetic-shadow probability to $0.1$. All preprocessing settings, mask-generation parameters, and final hyperparameters are fixed across experiments. Each test input is generated using 42 random seed. 
Due to the computational cost of video diffusion training, each model variant is trained once, and each test video is generated once using a fixed random seed.
The user study involves 12 participants evaluating 40 videos.
For each video, participants assign two scores from 1 to 10: one for
painting plausibility and one for temporal consistency. The final score is
computed as the average of the two normalized scores.

\section{Additional Experimental Results}

\begin{table*}[t]
\centering

\setlength{\tabcolsep}{7pt}
\renewcommand{\arraystretch}{1.08}
\resizebox{0.85\textwidth}{!}{
\begin{tabular}{llccccccc}
\toprule
Task & Variant
& \makecell{Motion\\Smooth. $\uparrow$}
& \makecell{Subj.\\Consist. $\uparrow$}
& \makecell{Aes.\\Qual. $\uparrow$}
& \makecell{Img.\\Qual. $\uparrow$}
& PSNR $\uparrow$
& SSIM $\uparrow$
& LPIPS $\downarrow$ \\
\midrule

\multirow{8}{*}{\textbf{Inpaint}}
& 6-block
& 0.9769 & 0.9500 & 0.4394 & 0.5887
& 22.2076 & 0.7892 & 0.1377 \\

& 10-block
& 0.9752 & 0.9501 & 0.4387 & 0.5886
& 23.1041 & 0.8127 & 0.1442 \\

& 15-block
& 0.9768 & 0.9510 & 0.4391 & 0.5949
& 23.1641 & 0.7977 & 0.1395 \\

& w/o NC and PL
& 0.9769 & 0.9508 & 0.4392 & 0.5950
& 25.0576 & 0.8176 & 0.1252 \\

& w/o $\mathcal{L}_{rel}$
& 0.9783
& 0.9558
& 0.4468
& 0.6032
& 20.4221
& 0.6246
& 0.2515 \\

& \textbf{ours}
& \textbf{0.9783}
& \textbf{0.9566}
& \textbf{0.4493}
& \textbf{0.6079}
& \textbf{27.8870}
& \textbf{0.8428}
& \textbf{0.1084} \\

\bottomrule
\end{tabular}
}
\caption{Additional ablations on video inpainting. The 6-, 10-, and 15-block variants disable NC, PL, and $\mathcal{L}_{rel}$ to isolate the effect of CG-Stream depth, while all component ablations use a 10-block CG-Stream.}
\label{tab:additional_inpaint_ablation}
\end{table*}

\subsection{VLM-based Evaluation}
We further conduct a VLM-based evaluation to assess the quality of painted videos.
This evaluation focuses on whether the generated results are visually plausible and temporally stable from a semantic and structural perspective. 
Since the evaluation targets differ between video inpainting and outpainting, we design two task-specific prompts and use a unified two-dimensional scoring scheme.
For both tasks, the vision-language model is required to return two scores in the range of 1--10, together with a short piece of localized evidence indicating where the issue occurs and what artifact is observed.

\textbf{Evaluation for video inpainting.}
For inpainting, we focus on whether the result is visually natural and semantically plausible, as well as whether it remains stable over time. 

\begin{itemize}
\item \emph{Inpainting Plausibility}, measures whether the result remains visually plausible after object removal, with particular attention to residual shadows or other inconsistent traces left around the painted area. 

\item \emph{Temporal Consistency}, measures whether the generated video remains stable over time, penalizing flicker, jitter, popping artifacts, drifting textures, and unstable boundaries. 
\end{itemize}

\textbf{Evaluation for video outpainting.}
For outpainting, we instead assess whether the expanded region can be naturally integrated with the visible content in both semantic and structural aspects, while remaining temporally consistent. 
\begin{itemize}
\item \emph{Outpainting Plausibility}, evaluates whether the expanded region is semantically reasonable and whether it transitions smoothly from the original visible region. 
To avoid rewarding over-smoothed outputs, the prompt additionally enforces a blur-aware criterion: if the outpainted area is clearly blurry or lacks details compared with nearby known regions, the painting score must be penalized accordingly. 

\item \emph{Temporal Consistency}, evaluates whether the expanded content remains stable over time, especially in the generated region and around the boundary between known and synthesized content. 
\end{itemize}

\subsection{Additional Ablation Studies}

Table~\ref{tab:additional_inpaint_ablation} reports additional ablations on the number of the CG-Stream, the proposed logit modulations, and reliability supervision.
To isolate the effect of CG-Stream depth, the 6-, 10-, and 15-block variants are trained without NC, PL, or $\mathcal{L}_{rel}$. 
Increasing the depth from 6 to 10 blocks improves PSNR and SSIM, while using 15 blocks provides only a marginal PSNR gain and produces inconsistent changes in the remaining metrics. We therefore adopt a 10-block CG-Stream as an accuracy–efficiency trade-off.

All subsequent component ablations use the same 10-block CG-Stream. Removing both NC and PL degrades all full-reference metrics, showing that reliability prediction alone is insufficient to regulate cross-region interactions. More importantly, removing reliability supervision causes substantial drops in PSNR, SSIM, and LPIPS.
This result indicates that explicit reliability targets are
essential for learning a structurally meaningful reliability map
rather than an unconstrained modulation signal.

Without $\mathcal{L}_{rel}$, the detached $r$ cannot be calibrated by the FM loss, so the unreliable map may misguide attention and perform worse than using no reliability modulation.

\subsection{Additional Qualitative Comparisons}
\begin{figure*}[tb]
  \centering
    \includegraphics[width=1.0\linewidth]{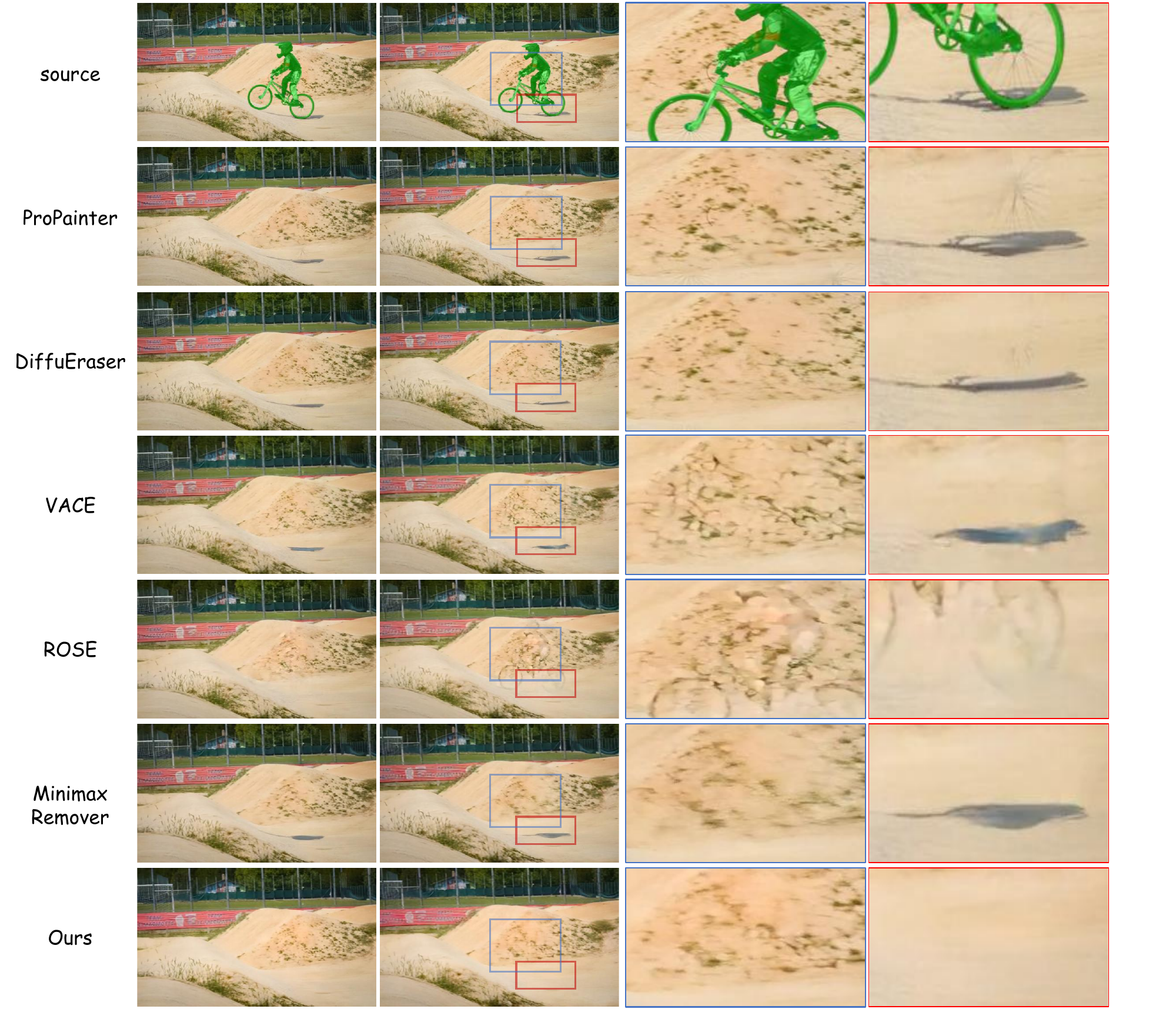}
  \caption{\textbf{Complete qualitative comparison on video
  inpainting.}
  The first row shows the input video and the corresponding
  target mask. The remaining rows show the results of different
  methods. The enlarged regions highlight background reconstruction
  and shadow removal. ContextPainter removes both the target object
  and its associated cast shadow while maintaining temporally
  coherent background content.}
  \label{fig:s_inpaint}
\end{figure*}

\paragraph{Video Inpainting.}
Figure~\ref{fig:s_inpaint} presents the complete qualitative
comparison on video inpainting. ProPainter, DiffuEraser, VACE,
and MinimaxRemover fail to completely remove the cast shadow
associated with the target object. These residual shadows produce
visually inconsistent traces even when the foreground object itself
has been removed.

ROSE suppresses a larger portion of the cast shadow, but may
retain residual object contours and exhibit temporal flickering in
the reconstructed region. In contrast, ContextPainter removes both
the foreground object and its associated shadow while reconstructing
spatially coherent background content. The generated region also
remains stable across frames, without noticeable object regeneration
or boundary flickering.

\begin{figure*}[tb]
  \centering
    \includegraphics[width=1.0\linewidth]{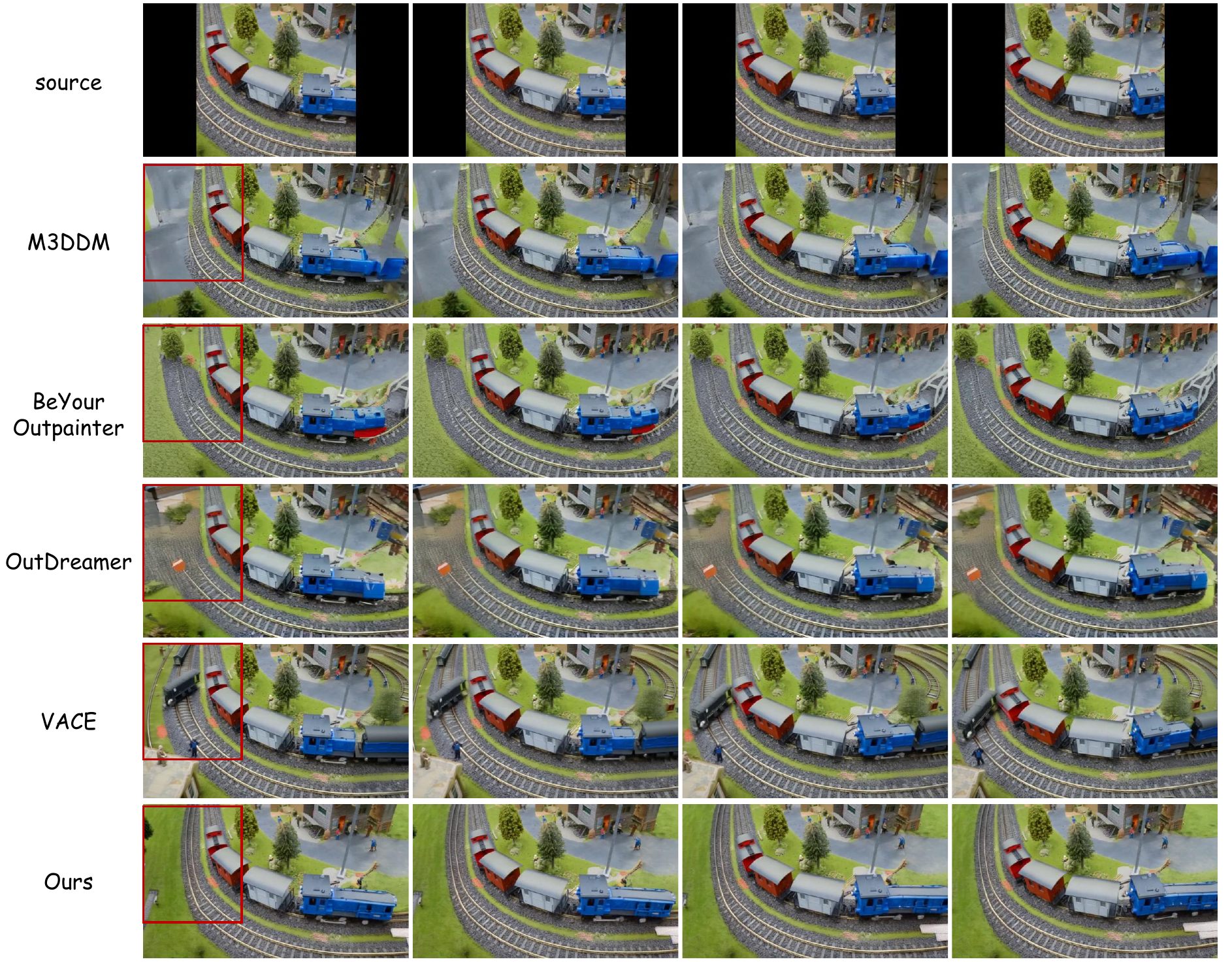}
  \caption{\textbf{Complete qualitative comparison on video
  outpainting.}
  The first row shows the masked input video with the central
  visible region retained. The remaining rows show the results
  of different methods. Red dashed lines indicate the boundaries
  between the visible and synthesized regions. ContextPainter
  generates more coherent structures and temporally stable content
  in the expanded regions.}
  \label{fig:s_outpaint}
\end{figure*}

\paragraph{Video Outpainting.}
Figure~\ref{fig:s_outpaint} presents the complete qualitative
comparison on video outpainting. M3DDM generates severely blurred
content in the expanded regions. OutDreamer preserves more semantic
content than M3DDM, but its synthesized areas remain less detailed
and noticeably blurrier than those produced by ContextPainter.

BeYourOutpainter and VACE exhibit structural and temporal
inconsistencies. In the shown example, BeYourOutpainter produces
broken rail tracks, while the train generated by VACE drifts across
frames. In contrast, ContextPainter produces coherent rail geometry,
stable object structures, and detailed textures while maintaining
smooth transitions across the mask boundaries.

\begin{figure}[tb]
  \centering
    \includegraphics[width=0.9\linewidth]{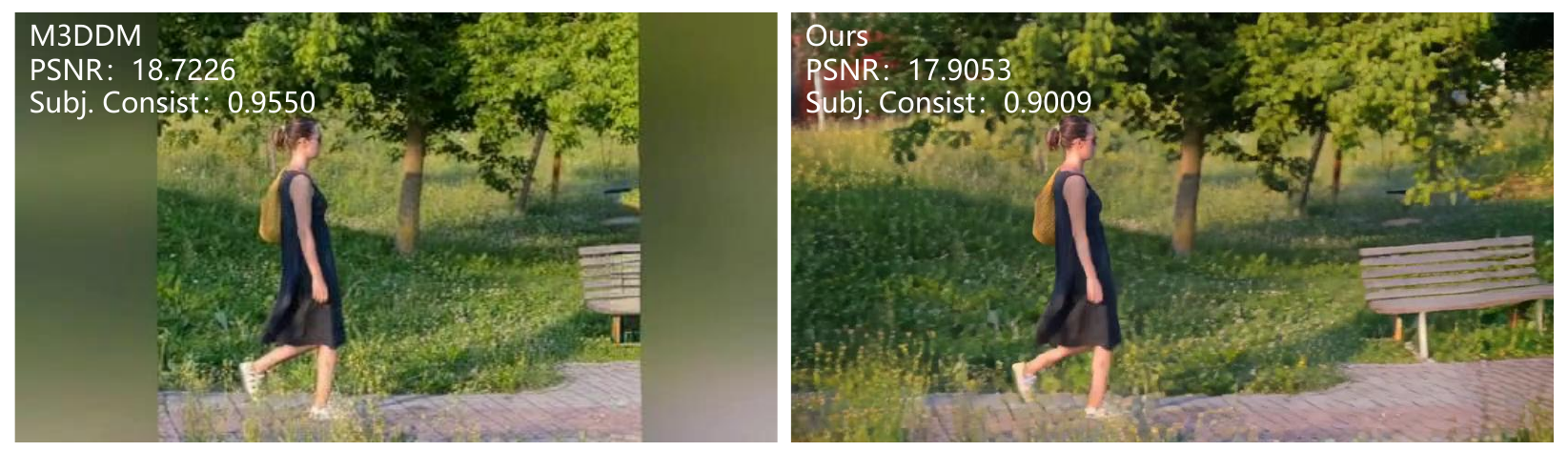}
    \rule{\linewidth}{0pt}
  \caption{\textbf{An example of metric bias in video
  outpainting.}
  M3DDM obtains higher PSNR and Subject Consistency but produces
  a visibly over-smoothed result. ContextPainter preserves sharper
  structures and more local details, illustrating that reconstruction-oriented metrics may favor blurry predictions.}
  \label{fig:metric_bias}
\end{figure}

\subsection{Additional Analysis}

Full-reference and consistency-oriented metrics may sometimes
favor over-smoothed results. As shown in \cref{fig:metric_bias}, M3DDM achieves higher PSNR and
Subject Consistency than ContextPainter, although its generated region is visibly blurrier and contains substantially fewer local
details.
This example illustrates that reconstruction-oriented metrics
alone may not fully characterize perceptual outpainting quality.
It also motivates our use of blur-aware VLM evaluation and human
assessment in addition to conventional quantitative metrics.

\begin{figure}[tb]
  \centering
    \includegraphics[width=0.9\linewidth]{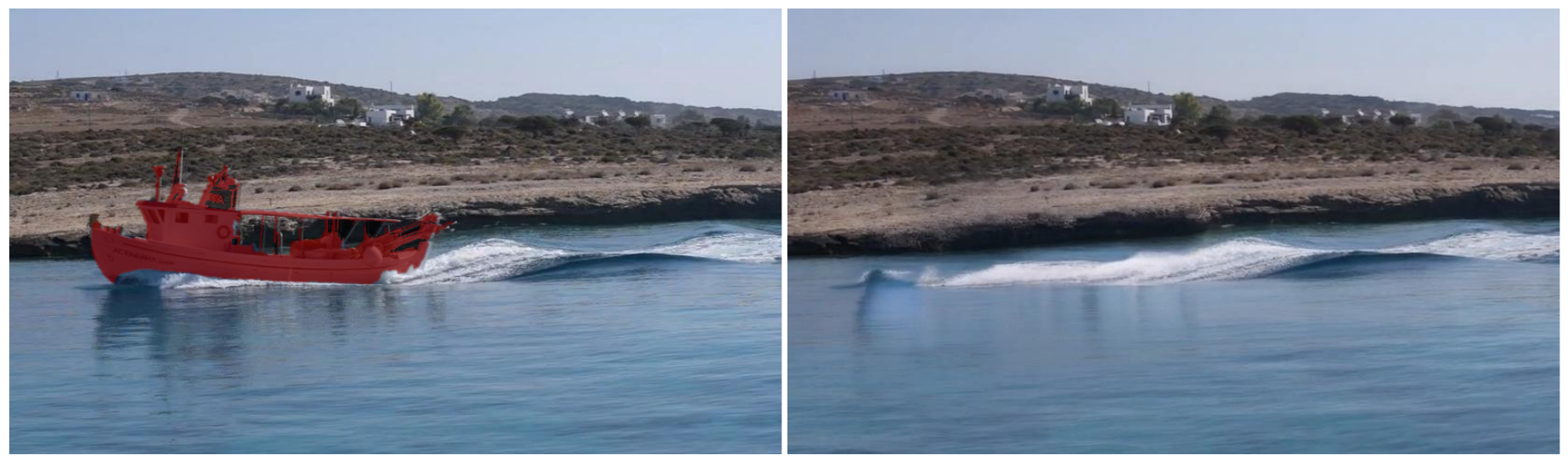}
    \rule{\linewidth}{0pt}
  \caption{\textbf{Generalization to reflection removal.}
  ContextPainter removes both the target object and its associated
  reflection without explicit reflection-specific supervision,
  demonstrating the generalization of the learned reliability
  mechanism to other partially reliable visual cues.}
  \label{fig:reflection}
\end{figure}

Although the reliability supervision is constructed primarily
using synthetic cast shadows, the learned reliability mechanism
can generalize to other object-associated visual effects. As shown
in Figure~\ref{fig:reflection}, ContextPainter removes not only
the target object but also its correlated reflection, even though
reflection-specific supervision is not explicitly introduced
during training.
This result suggests that the predicted reliability map does not
merely memorize the appearance of synthetic shadows. Instead, it
can identify other partially reliable regions whose visual content
is correlated with the removed object.

\section{Limitations}
Although ContextPainter effectively handles cast shadows and some object-associated effects, it may still fail when secondary effects extend far beyond the annotated object region. For
example, long wakes, splashes, large illumination changes, or complex interactions with surrounding objects may not be fully
identified as unreliable context.

In addition, very large outpainting regions with limited visible
evidence remain challenging. Under such settings, the model may
generate semantically plausible but geometrically inaccurate
structures or gradually lose temporal consistency. Improving the
modeling of long-range causal effects and global scene geometry
is an important direction for future work.

